\documentclass[11pt,letterpaper]{arxiv}
\PassOptionsToPackage{capitalize,noabbrev}{cleveref}
\RequirePackage{fix-cm}
\usepackage{embodiverse-gott}
\usepackage{prime-layout}
\title{Scaling Robotic Problem Solving Agents\\through RL in Programmable Physical Worlds}
\author[1,*]{Xiaowen~Qiu}
\author[1,*]{Qinhong~Zhou}
\author[2]{Diyi~Hu}
\author[3]{Keyue~Jiang}
\author[1]{Zeyuan~Yang}
\author[1]{Yuncong~Yang}
\author[1]{Jiaben~Chen}
\author[1]{Hongxin~Zhang}
\author[1]{Chunru~Lin}
\author[1]{Aneesh~Sathe}
\author[1]{Yian~Wang}
\author[1]{Sunli~Chen}
\author[4]{David~Held}
\author[5]{Jiajun~Wu}
\author[6]{Thomas~L.~Griffiths}
\author[5]{Yejin~Choi}
\author[7]{Wojciech~Matusik}
\author[7]{Joshua~B.~Tenenbaum}
\author[8]{Hanqing~Zeng}
\author[1]{Chuang~Gan}
\affil[1]{University~of~Massachusetts~Amherst}
\affil[2]{Independent~Researcher}
\affil[3]{University~College~London}
\affil[4]{Carnegie~Mellon~University}
\affil[5]{Stanford~University}
\affil[6]{Princeton~University}
\affil[7]{Massachusetts~Institute~of~Technology}
\affil[8]{Meta}
\date{}
\pdfauthor{Xiaowen Qiu, Qinhong Zhou, Diyi Hu, Keyue Jiang, Zeyuan Yang, Yuncong Yang, Jiaben Chen, Hongxin Zhang, Chunru Lin, Aneesh Sathe, Yian Wang, Sunli Chen, David Held, Jiajun Wu, Thomas L. Griffiths, Yejin Choi, Wojciech Matusik, Joshua B. Tenenbaum, Hanqing Zeng, Chuang Gan}
\teaserfigure[\textbf{PRIME writes code to control a robot over multiple turns.} On a real xArm7, PRIME (a) reads the formula on the card and locates the axes drawn on the whiteboard, (b) computes the path of the curve in the frame of the board, and (c) draws the curve with one call. Purple marks turns with arm motion. The right panel shows zero-shot success on four benchmarks.\label{fig:teaser}]{%
  \includegraphics[width=\linewidth]{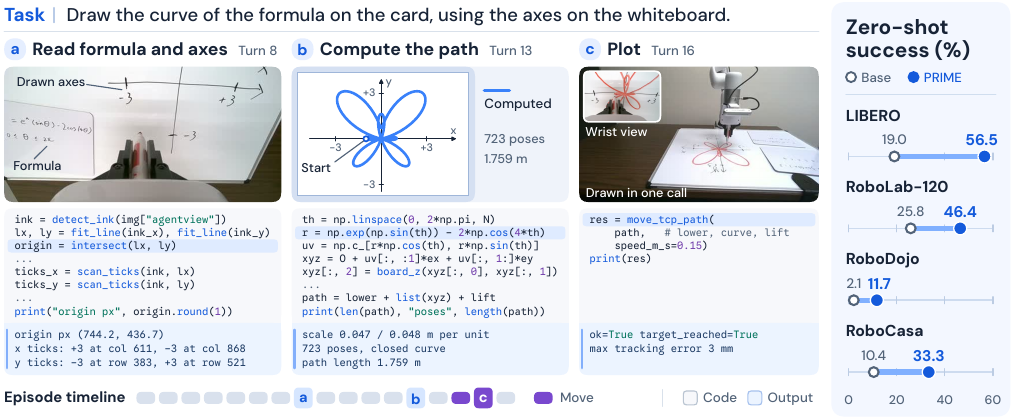}%
}
\begin{document}
\begin{abstract}
In the digital world, general-purpose coding agents devise, execute, and refine their own solutions over multiple turns.
To bring that same flexibility to robot control, we introduce PRIME, a framework for multi-turn reinforcement learning (RL) in programmable physical worlds where \emph{both tasks and actions are programs}.
At each turn, the agent writes and executes Python to decide what to measure from raw RGB-D observations, how to compute a trajectory, and when to act.
A separate coding agent builds 512 procedural environments that generate task instances and verify success, scaling the range of training objectives without prescribing solutions.
Using only binary success rewards in simulation, we train an open-weight 27B vision-language model without demonstrations, supervised fine-tuning, or external learned perception models.
With the same prompt and Python interface, PRIME achieves 1.8--5.6\texttimes{} the base model's zero-shot success rate across four held-out manipulation benchmarks (reaching 56.5\% on LIBERO and 46.4\% on RoboLab-120).
Scaling from 32 to 512 training environments at a fixed number of RL updates raises success by 25.8 percentage points on LIBERO and doubles it on RoboCasa.
Compared with the base model, PRIME completes LIBERO tasks in fewer turns on average, yet is more likely to check the scene before retrying a failed grasp.
Across 25 matched trials spanning five tasks on a real xArm7, PRIME achieves 92\% success, compared with 28\% for the base model.
Project page: \url{https://umass-embodied-agi.github.io/PRIME/}
\end{abstract}
\maketitle
\section{Introduction}
\label{sec:introduction}

General-purpose coding agents solve complex problems in the digital world by writing programs, inspecting the results, and refining their solutions over multiple turns~\citep{yang2024sweagent,wang2024codeact}. They are free to choose both how to approach a problem and how to check their progress. As code emerges as an interface for robot control~\citep{liang2023code,fu2026capx}, how can we train agents to act with that same flexibility in the physical world?

A grasp command can execute without error and still leave the gripper empty. A failed grasp may even displace the object, invalidating earlier measurements. The agent must decide what to measure, how many motions to execute before checking the result, and how to recover from failure. We argue that agents should be free to make these decisions and learn from experience what works.

We introduce \textbf{PRIME}, a framework for multi-turn reinforcement learning (RL) in \emph{programmable physical worlds}, where \emph{both tasks and actions are programs}. At each turn, the agent writes and executes code in a persistent Python session, drawing on its pretrained coding skills and delegating numerical computation to the interpreter~\citep{gao2023pal,chen2023program}. It works directly with raw \mbox{RGB-D} observations without external learned perception or grasping models. The agent decides how to interleave perception, computation, and control, how many actions to take in each turn, and when to reuse or revise earlier code.

To train the agent to use this flexibility, we vary what the robot must accomplish. One procedure may suffice to clear a table across many layouts, whereas sorting the same objects also requires deciding where each belongs. Making tasks programmable lets us scale the range of objectives without prescribing solutions: one coding agent writes programs that generate problems and verify success, while the robot agent learns to write programs that solve them. For sorting, the verifier checks that each object ends up in the correct container, leaving the order, grasps, and motions to the robot (\cref{fig:procenv}). We build 512 procedural environments in MuJoCo~\citep{todorov2012mujoco}, with a coding agent writing most of the environment code and humans verifying it.

We train Qwen3.8-27B~\citep{qwen2026qwen38}, an open-weight vision-language model, entirely in simulation without demonstrations or supervised fine-tuning. Within each episode, execution feedback guides code revisions; across repeated attempts at the same task instance, we compare binary outcomes so that only groups with both successes and failures provide a learning signal for every turn, including turns spent gathering information. Because this requires some initial success, the choice of action space matters from the start: fewer groups contain only failures when the model writes code than when it predicts one end-effector pose per turn~\citep{tang2026pear}. After 30 RL updates on the same 512 environments, training success reaches 19\% with code and 9\% with poses (\cref{tab:interface}).

At a fixed number of RL updates, scaling from 32 to 128 to 512 environments steadily improves zero-shot success on LIBERO~\citep{liu2023libero} and RoboCasa~\citep{nasiriany2024robocasa} (\cref{fig:scaling}). With the same prompt and Python interface, PRIME achieves 1.8--5.6\texttimes{} the base model's success rate across four held-out benchmarks (\cref{tab:main}).
Although trained without external perception or grasping models, PRIME can also use new tools at test time, improving success rates by 5.0--5.7 percentage points across three benchmarks without further training (\cref{sec:tools}).

How does training on task success alone change the agent's behavior? In simulated billiards, the base model computes collision geometry on every direct shot, but only 32\% of its plans specify a viable direction. After RL, this fraction rises to 60\%, and direct-shot success nearly doubles from 20\% to 38\% (\cref{tab:prime-aim}). On LIBERO, PRIME issues more commands per motion turn and is more likely than the base model to request a new observation before retrying a failed grasp (95.2\% vs.\ 67.3\%, \cref{tab:behavior}).

We deploy the same policy on a real xArm7 without any real-robot training data. Across 25 matched trials on five tasks, PRIME achieves 92\% success, compared with 28\% for the base model (\cref{tab:real}). Together, these results show that pairing a code-based action interface with diverse procedural environments lets pure RL in simulation transfer directly to unseen benchmarks and real hardware.

\Needspace{5\baselineskip}
\section{Related Work}
\label{sec:related-work}

\paragraph{Code as robot policies.} Vision-language-action models~\citep{brohan2023rt2,kim2024openvla,black2024pi0} learn robot control from demonstrations and output low-level actions. A different line of work lets a language model control robots by writing programs. Code as Policies~\citep{liang2023code} prompts a language model to write policy code that calls perception and control APIs. ProgPrompt~\citep{singh2023progprompt} and VoxPoser~\citep{huang2023voxposer} use generated programs for task planning and for composing 3D value maps. CaP-X~\citep{fu2026capx} benchmarks coding agents for manipulation and studies how to improve them, including with reinforcement learning (RL). Recent studies connect general-purpose models to robots through tool harnesses and examine how the harness and the interface affect performance~\citep{yuan2026uni,wang2026justrua,chen2026ruibench,lai2026harness}. In most of these systems, the model is prompted and not trained, and its programs rely on existing perception modules. PRIME also acts by writing code, but the model is trained with RL over multi-turn episodes without demonstrations, and its programs process raw RGB-D observations.

\paragraph{Coding agents.} Coding agents such as SWE-agent~\citep{yang2024sweagent} and CodeAct~\citep{wang2024codeact} let a language model act by executing code and reading the result over many turns. Such models can be trained from outcome rewards with group-based policy-gradient methods such as GRPO~\citep{shao2024deepseekmath} and DAPO~\citep{yu2025dapo}. Our interface and our training recipe come from this line of work.

\paragraph{Scaling scene and task diversity.}
ProcTHOR~\citep{procthor} and RoboCasa~\citep{robocasa} use procedural
generation to create diverse indoor scenes. GenSim~\citep{gensim}, RoboGen~\citep{robogen}, and many other works~\citep{zhang2026gs,lin2026robowits,ma2024eureka,yu2023language,xie2024text2reward,katara2024gen2sim,ha2023scaling} use foundation models and coding agents to propose tasks or generate reward and success functions. Real-to-sim methods reconstruct
tasks from robot videos~\citep{robouniverse} and can generate variants
of reconstructed scenes and tasks~\citep{simfoundry}.
Recent studies report gains in generalization from increasing the
number of scenes for a given task~\citep{real2worlds2real} and from
expanding the set of training tasks~\citep{robocasa365,roma}.
In PRIME, each task program specifies how to sample a scene and
how to check success. We study how zero-shot transfer varies with
the number of task programs at a fixed number of RL updates.

\begin{table}[!htb]
\centering
\caption{\textbf{Training sources and policy interfaces.}
  Of the 17 recent studies, 13 train on LIBERO or its variants.
  PRIME trains on 512 procedural environments and holds out all four benchmarks.}
\label{tab:robot-agent-map}
\begingroup
\fontsize{9}{10.3}\selectfont
\setlength{\tabcolsep}{3pt}
\renewcommand{\arraystretch}{1.10}

\definecolor{primeInk}{HTML}{202F3D}
\definecolor{primeGray}{HTML}{4D5C6A}
\definecolor{primeRule}{HTML}{BFCAD3}

\newcommand{\taskbreak}{%
  \arrayrulecolor{primeRule}
  \specialrule{0.38pt}{2.2pt}{2.2pt}}
\newcolumntype{G}[1]{%
  >{\raggedright\arraybackslash}
  p{\dimexpr#1\linewidth-2\tabcolsep\relax}}
\newcolumntype{H}[1]{%
  >{\centering\arraybackslash}
  p{\dimexpr#1\linewidth-2\tabcolsep\relax}}
\newcommand{\taskyes}{\textcolor{primeInk}{\checkmark}}
\newcommand{\taskno}{\textcolor{primeGray!65}{--}}

\begin{tabular}{G{.262}G{.369}G{.100}G{.161}H{.057}H{.051}}
\arrayrulecolor{primeInk}\toprule
\textbf{Method}
& \textbf{Training sources}
& \textbf{Actions}
& \textbf{Perception aids}
& \textbf{SFT}
& \textbf{RL} \\
\midrule

Neso-27B~\citep{li2026neso}
& LIBERO
& API calls & None & \taskno & \taskyes \\

Phycoder~\citep{phycoder}
& LIBERO
& API calls & None & \taskno & \taskyes \\

TurboRUA~\citep{zhang2026turborua}
& LIBERO
& API calls & None & \taskyes & \taskyes \\

EmbodyAgent~\citep{dai2026embodyagent}
& LIBERO
& Python & None & \taskyes & \taskyes \\

CaPtain~\citep{fan2026captain}
& LIBERO
& Python & External tools & \taskyes & \taskyes \\

Fast-RUA (no SFT)~\citep{guo2026fastrua}
& LIBERO
& Python & External tools & \taskno & \taskyes \\

\taskbreak

AgenticRoboRL (CaP-X)~\citep{liu2026agenticroborl}
& LIBERO-PRO
& Python & Privileged state & \taskyes & \taskyes \\

PyRUA-Lean Coder v0.1~\citep{si2026pyrua_lean}
& LIBERO-PRO
& Python & External tools & \taskno & \taskyes \\

\taskbreak

PEAR~\citep{tang2026pear}
& LIBERO, RoboDojo
& API calls & None & \taskno & \taskyes \\

\addlinespace[1.40pt]

RoboHarness-RL~\citep{li2026roboharness}
& LIBERO-PRO, RoboTwin~2.0
& API calls & External tools & \taskyes & \taskyes \\

\addlinespace[1.40pt]

PyRUA-Coder 1.0~\citep{si2026pyrua}
& LIBERO, RoboDojo
& Python & External tools & \taskyes & \taskyes \\

\addlinespace[1.40pt]

Lento 1.0~\citep{zhang2026lento}
& LIBERO-130, RoboTwin,\newline RoboCasa, RoboPainter
& Python & External tools & \taskyes & \taskno \\

\addlinespace[1.40pt]

Fast-RUA~\citep{guo2026fastrua}
& LIBERO, LIBERO-PRO, RoboDojo,\newline
  RoboTwin~2.0, RoboCasa
& Python & External tools & \taskyes & \taskyes \\

\addlinespace[1.40pt]

SPAR-9B~\citep{zhang2026spar}
& LIBERO, RoboDojo, RoboCasa-24, CALVIN,\newline
  RoboTwin~2.0, BridgeData~V2, Fractal
& API calls & None & \taskyes & \taskyes \\

\taskbreak

CaP-RL (S1)~\citep{fu2026capx}
& robosuite
& Python & Privileged state & \taskno & \taskyes \\

RoMA~\citep{hu2026roma}
& New task sets
& API calls & None & \taskyes & \taskyes \\

ZAP~\citep{zap}
& New task sets
& API calls & External tools & \taskyes & \taskyes \\

RoboUniverse-10K~\citep{liu2026robouniverse}
& New task sets
& Python & None & \taskyes & \taskno \\

\addlinespace[2.5pt]
\rowcolor{TemplateAccent!7}
\rule[-4.3pt]{0pt}{14.4pt}%
\textcolor{TemplateAccent}{\textbf{PRIME (ours)}}
& 512 procedural environments
& Python & None & \taskno & \taskyes \\

\arrayrulecolor{primeInk}\specialrule{.85pt}{0pt}{0pt}
\end{tabular}

\arrayrulecolor{black}
\endgroup
\end{table}

\paragraph{Post-training robot-use agents.}
\Cref{tab:robot-agent-map} compares recent approaches by action representation, external perception, and training.
With API calls, the agent selects operations and supplies their arguments. PEAR~\citep{pear} and Neso~\citep{neso} issue end-effector
commands, Phycoder~\citep{phycoder} predicts sequences
of waypoints, and RoboHarness-RL~\citep{roboharnessrl}
and ZAP~\citep{zap} interact with the robot through
predefined perception and control tools.
Agents that write Python can also define their own computations and control flow.
EmbodyAgent~\citep{embodyagent}, Fast-RUA~\citep{fastrua}, and
PyRUA-Coder~\citep{pyruacoder} train agents to act through Python
using supervised fine-tuning on expert trajectories followed by RL.
Fast-RUA also evaluates RL alone while retaining its 3D perception tools.
PyRUA-Lean Coder v0.1~\citep{si2026pyrua_lean} trains with RL alone and has access to SAM~3 and frozen robot skills.
In PRIME, we train a general-purpose coding agent with multi-turn RL
using only the binary reward returned by the task program.
The agent writes its own code to process raw RGB-D observations
and control the robot, revising the code in response to execution
feedback.

\section{PRIME}
\label{sec:prime}

\subsection{Interface: A Coding Agent with a Robot Arm}
\label{sec:policy}
PRIME controls the robot by writing and executing Python (\cref{fig:interface}). An episode is a multi-turn interaction. In each turn, the model receives the current robot state and RGB images from all cameras, reasons about the task, and submits one program through the \texttt{python\_exec} tool. The program has access to raw RGB-D observations through the robot API, including a 3D point cloud for each camera. The program runs in a Python session that persists for the whole episode. Its printed output and any error message are returned to the model at the start of the next turn, together with new images. The episode ends when the model calls the \texttt{finish} tool. This setup mirrors how a coding agent works in a terminal~\citep{yang2024sweagent,wang2024codeact}: the agent runs code, reads what comes back, and decides what to run next.

\begin{pairedpanel}[t]
\centering
\begin{minipage}[t]{0.47\linewidth}
  \vspace{0pt}
  \captionsetup{type=figure,hypcap=false}
  \centering
  \includegraphics[width=\columnwidth]{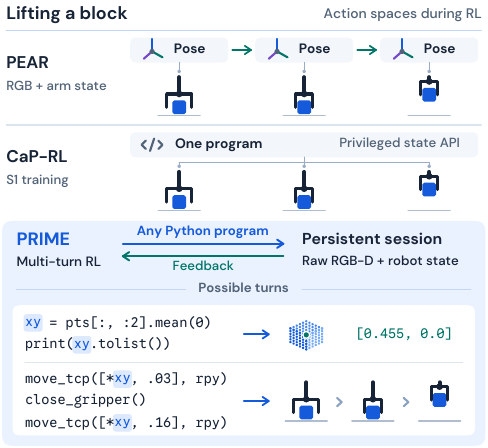}
  \caption{\textbf{Action spaces during RL.} PEAR~\citep{tang2026pear} predicts one end-effector pose per turn. In S1 training, CaP-RL~\citep{fu2026capx} generates one program per episode with access to privileged state. PRIME writes code each turn in a persistent Python session. For example, it can compute \texttt{xy} in one turn and reuse it for several motions in a later turn.}
  \label{fig:interface}
\end{minipage}%
\hfill
\begin{minipage}[t]{0.50\linewidth}
  \vspace{0pt}
  \captionsetup{type=table,hypcap=false}
  \caption{\textbf{Robot API.} PRIME can process RGB-D data and
  control the robot in one Python program.}
  \label{tab:api}
  \centering
  \begingroup
  \definecolor{apiInk}{HTML}{202F3D}
  \definecolor{apiLine}{HTML}{BFCAD3}
  \definecolor{apiBlue}{HTML}{144F98}
  \newcommand{\apirule}{%
    \arrayrulecolor{apiLine}\specialrule{.42pt}{4.2pt}{4.2pt}}
  \newcommand{\apicode}[1]{{%
    \leavevmode\color{apiBlue}\ttfamily
    \fontsize{8.35}{10.2}\selectfont #1}}
  \setlength{\tabcolsep}{4.0pt}
  \fontsize{9.15}{10.9}\selectfont
  \renewcommand{\arraystretch}{1.418}
  \begin{tabular}{
    @{\hspace{3pt}}
    >{\raggedright\arraybackslash}p{109pt}
    >{\raggedright\arraybackslash}p{\dimexpr\linewidth-123pt\relax}
    @{\hspace{3pt}}}
    \arrayrulecolor{apiInk}\toprule
    \textbf{Example call} & \textbf{Purpose} \\
    \midrule
    \apicode{get\_observation()}
      & Get RGB-D images, camera parameters and robot state \\
    \apicode{get\_cloud(camera=cam)}
      & Get a 3D point cloud \mbox{from depth} \\
    \apicode{get\_eef\_geometry()}
      & Read end-effector geometry \\
    \apirule
    \apicode{look()}
      & End the program and start the next turn with new images \\
    \apicode{show(img)}
      & Show an image to the model \\
    \apirule
    \apicode{move\_tcp(xyz, rpy)}
      & Move to a target pose \\
    \apicode{move\_tcp\_path(path)}
      & Follow a sequence of poses \\
    \apirule
    \apicode{close\_gripper()}
      & Close the gripper \\
    \apicode{release\_gripper()}
      & Open the gripper \\
    \apicode{set\_gripper(width)}
      & Set the opening width \\
    \apirule
    \apicode{wait(seconds)}
      & Wait for a specified duration \\
    \arrayrulecolor{apiInk}\bottomrule
  \end{tabular}
  \arrayrulecolor{black}
  \endgroup
\end{minipage}
\end{pairedpanel}

\paragraph{Robot API.} Inside a program, the model can use general-purpose Python libraries and a small robot API (\cref{tab:api}). The API provides functions for observation, visual feedback to the model, motion, and gripper control, and a wait utility. A motion command specifies one end-effector pose or a sequence of poses. The poses are linearly interpolated, and the whole path is solved jointly by cuRobo~\citep{sundaralingam2023curobo}. The motion does not avoid obstacles.

\paragraph{Properties.} Three properties of this interface matter for the rest of the paper. First, the granularity of a turn is not fixed: a program may only measure or compute without moving the robot, or it may execute a whole trajectory. Second, the model sees the result of every program, including errors, and can revise its code in the next turn. Third, variables and functions defined in one turn remain available in later turns.

\paragraph{No learned perception or skill models.} The interface contains no learned model for perception, grasping, or skills. Locating an object, measuring a distance, or fitting a plane is code that the model writes itself. We make this choice so that the model learns these abilities from raw observations.
The system prompt explains how an episode proceeds, documents the tools and the conventions of the robot and the environment, and gives general guidelines. Apart from the task instruction and the robot- and environment-specific conventions, it is the same in training, in benchmark evaluation, and on the real robot. The same interface is used in simulation and on the real robot.

\subsection{Procedural Environments}
\label{sec:tasks}
\begin{figure}[t]
  \centering
  \includegraphics[width=\textwidth]{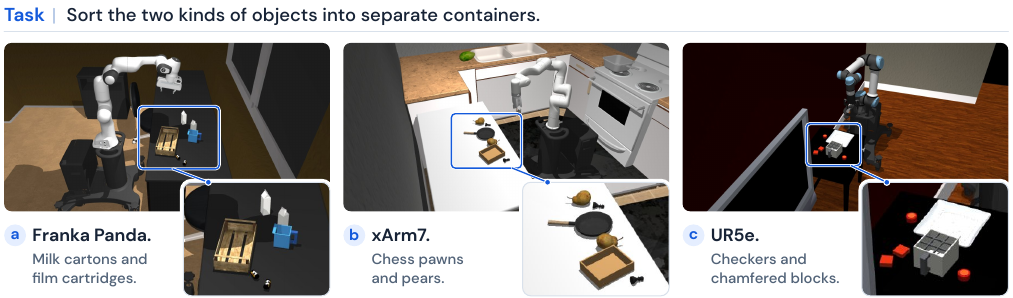}
  \caption{\textbf{Three instances of one procedural environment.} At each reset, the simulator samples the objects, containers, robot, scene, and camera pose. The sorting rule stays the same. Each inset enlarges the marked region.}
  \label{fig:procenv}
\end{figure}

We construct 512 procedural environments in MuJoCo~\citep{todorov2012mujoco}.
Each environment is a program that specifies how to generate a
scene, what task to give the agent, and how to check for success.
At every reset, it generates a new scene by sampling objects from
an asset library through semantic queries (Figure~\ref{fig:procenv}).
We refer to each generated scene as an instance. The asset library
contains objects from open-source datasets such as
Objaverse~\citep{deitke2023objaverse}, curated and annotated by a coding agent
with human verification.

\paragraph{Environment authoring.}
To add an environment, a coding agent first proposes a task
instruction, a success check, and a distribution over objects and
their placements. It identifies potential shortcuts that would
satisfy the check without accomplishing the intended task.
We require the sampling ranges to be as broad as the task permits.
A human reviews the proposal for consistency between the instruction
and the success check. Once the proposal is approved, the coding
agent implements the environment and writes a scripted solution
for one fixed instance. We verify that the success check first
passes upon task completion and review the rendered rollout before
adding the environment to the training set. The scripted solution
is used only for validation and is never provided to the policy.

\paragraph{Randomization.} Beyond the objects, each reset also samples the robot (Franka Panda, UR5e, xArm7, or ARX X5), the surrounding scene from iTHOR~\citep{kolve2017ai2thor}, and the pose of the third-person camera, which is sampled on a half circle around the center of the scene with a radius drawn from a fixed range. We further perturb the camera calibration and add depth noise modeled after real depth cameras.
The language instruction is generated per instance and refers to the sampled objects.

\paragraph{Success check and reward.} Success is evaluated on the simulator state. The check constrains the final state. In the environment of \cref{fig:procenv}, for example, every object must rest inside the container assigned to its kind. Where needed, the check also constrains the process: another environment requires the robot to pick up an object before it opens a door. The reward is sparse and binary: the model receives 1 if the check passes at the end of the episode and 0 otherwise.

\subsection{Multi-Turn Reinforcement Learning}
\label{sec:training}
We post-train Qwen3.8-27B~\citep{qwen2026qwen38} with reinforcement learning alone. There is no supervised fine-tuning stage and no demonstration data. All parameters of the model are updated.

\paragraph{Rollouts.} At each training step, we sample procedural environments and instance seeds uniformly at random, without a curriculum. For each sampled instance, the model runs a group of $G=8$ episodes from the same initial scene. An episode ends when the simulator reports success, when the model calls \texttt{finish}, or when its budget of turns, control steps, or generated tokens is used up. The reward is 1 for a successful episode and 0 otherwise. There is no other reward term and no penalty.

\paragraph{Objective.} We use group-relative advantages as in GRPO~\citep{shao2024deepseekmath}. For an episode with reward $r_i$ in a group with rewards $r_1,\dots,r_G$, the advantage is $A_i = (r_i - \mathrm{mean}(r))/\mathrm{std}(r)$. We treat a whole episode as one token sequence and apply the same advantage $A_i$ to every token that the model generates in it, including its reasoning and its code, with no discount across turns. Tool outputs and images are part of the context but not of the loss. The loss is the REINFORCE objective~\citep{williams1992simple} averaged over tokens, with no ratio clipping, no KL penalty, and no entropy bonus.

A group in which all episodes succeed or all episodes fail gives no learning signal. Following DAPO~\citep{yu2025dapo}, we discard such groups and keep sampling until a step has 32 groups with mixed outcomes, so each update uses 256 episodes. Rollout collection and training run asynchronously, which means that some episodes come from a slightly older policy. We correct for this lag with score centering~\citep{marek2026score} instead of importance weights.

\paragraph{Training setup.} We train for 100 steps with AdamW and a constant learning rate of $10^{-6}$, with one update per step, and we use the checkpoint at step 100. The models trained on 32, 128, and 512 environments use the same recipe and the same number of steps. Training runs on four nodes with eight NVIDIA H100 GPUs each.

\Needspace{5\baselineskip}
\section{Experiments}
\label{sec:experiments}

\subsection{Experimental Setup}
\label{sec:protocol}
We evaluate three models, trained on 32, 128, and 512 procedural environments as described in \cref{sec:training}. Unless stated otherwise, PRIME refers to the model trained on 512 environments.

\paragraph{Benchmarks.} We evaluate on four public manipulation benchmarks: LIBERO~\citep{liu2023libero}, RoboLab-120~\citep{yang2026robolab}, RoboDojo~\citep{chen2026robodojo}, and RoboCasa~\citep{nasiriany2024robocasa}. None of them is used in training, so all results on these benchmarks are zero-shot. The benchmarks cover both single-arm and bimanual robots.

\paragraph{Baselines.} \emph{Base} is Qwen3.8-27B before robot training. It is evaluated with the same interface and the same prompt as PRIME, so the difference between the two comes from training alone. For reference, we also list the results reported by PEAR~\citep{tang2026pear}, which trains the same base model with RL but outputs one end-effector pose per turn.

\paragraph{Protocol.} All our models use the interface and the prompt of \cref{sec:policy}. Success is decided by the success check of each benchmark, and we report success rates. An episode ends when the model calls \texttt{finish}, or when it reaches the turn limit or the control-step budget. On RoboLab-120, we follow the default protocol. On LIBERO, RoboDojo, and RoboCasa, we allow more control steps than the default limits. On RoboDojo, we use the detailed instructions that the benchmark provides. On RoboCasa, we extend the instructions so that they state conditions of the success check that the original instructions leave implicit. For the success rates in \cref{tab:main}, Base and PRIME use the same budgets and instructions.

\subsection{Learning and Zero-Shot Transfer}
\label{sec:zero-shot}
\begin{figure}[t]
\centering
\begin{minipage}[t]{0.485\linewidth}
  \vspace{0pt}
  \captionsetup{type=figure,hypcap=false}
  \centering
  \includegraphics[width=\linewidth]{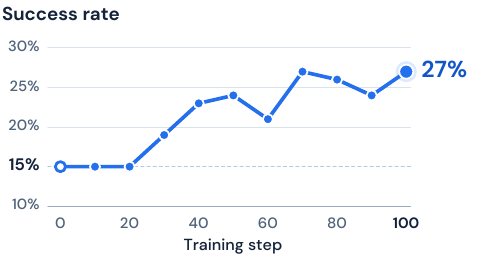}
  \caption{Success rate on the 512 training environments.}
  \label{fig:trainval}
\end{minipage}%
\hfill
\begin{minipage}[t]{0.485\linewidth}
  \vspace{0pt}
  \captionsetup{type=figure,hypcap=false}
  \centering
  \includegraphics[width=\linewidth]{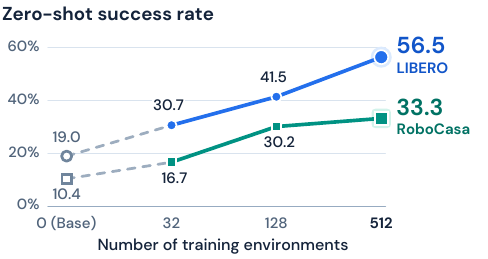}
  \caption{Zero-shot success as the number of training environments increases at a fixed number of RL updates. Open markers show the base model before robot training.}
  \label{fig:scaling}
\end{minipage}
\end{figure}

\paragraph{Learning.} \cref{fig:trainval} shows the success rate on the training environments during training. It rises from about 15\% at the start of training to 27\% at step 100.

\begin{table}[!htbp]
  \caption{Zero-shot success rate (\%) on four public benchmarks. Base and PRIME are trained on none of them. $^\dagger$PEAR is trained on LIBERO. We report results from the original PEAR paper~\citep{tang2026pear}. The last row adds new tools at test time (\cref{sec:tools}).}
  \label{tab:main}
  \centering
  \small
  \begin{tabular*}{\linewidth}{@{\extracolsep{\fill}}lcccc@{}}
    \toprule
    Model & LIBERO & RoboLab-120 & RoboDojo & RoboCasa \\
    \midrule
    Base & 19.0 & 25.8 & 2.1 & 10.4 \\
    PEAR & 74.4$^\dagger$ & 37.3 & -- & -- \\
    PRIME & 56.5 & \textbf{46.4} & \textbf{11.7} & \textbf{33.3} \\
    \midrule
    PRIME + tools & 61.5 & 51.7 & 17.4 & -- \\
    \bottomrule
  \end{tabular*}
\end{table}

\paragraph{Zero-shot transfer.} \cref{tab:main} shows the main results. PRIME improves over the base model on all four benchmarks, although it is trained on none of them. The success rate rises from 19.0\% to 56.5\% on LIBERO, from 25.8\% to 46.4\% on RoboLab-120, from 2.1\% to 11.7\% on RoboDojo, and from 10.4\% to 33.3\% on RoboCasa. Base and PRIME share the same interface and the same prompt, so these gains come from RL in the procedural environments.

\cref{tab:main} also lists the results reported by PEAR for reference. LIBERO is part of the training set of PEAR, so its 74.4\% there is not zero-shot. On RoboLab-120, which neither model is trained on and where both follow the default protocol, PEAR reports 37.3\% and PRIME reaches 46.4\%.

\subsection{Scaling the Number of Procedural Environments}
\label{sec:scaling}
We train three models on nested sets of 32, 128, and 512 procedural environments. The training recipe, the number of steps, and the number of episodes per step are the same for the three models, so they are trained on the same number of RL updates. A model trained on more environments therefore sees each environment less often.

\cref{fig:scaling} shows the zero-shot success rate on LIBERO and RoboCasa. On both benchmarks, the success rate increases with the number of training environments. On LIBERO, it rises from 30.7\% with 32 environments to 41.5\% with 128 environments and 56.5\% with 512 environments. On RoboCasa, it rises from 16.7\% to 30.2\% and 33.3\%. Since the amount of training data is the same, these gains come from the diversity of the environments.

\subsection{Code versus Pose Actions}
\label{sec:interface}
We compare the code interface with the pose interface of PEAR~\citep{tang2026pear}, in which the model outputs one end-effector pose per turn. All comparisons use the same base model. \cref{tab:interface} summarizes them.

\begin{table}[t]
  \caption{Code actions versus pose actions with the same base model.}
  \label{tab:interface}
  \centering
  \small
  \begin{tabular*}{\linewidth}{@{\extracolsep{\fill}}lcc@{}}
    \toprule
     & Pose & Code \\
    \midrule
    Base model, LIBERO (\%) & 1.6 & 19.0 \\
    Base model, RoboLab-120 (\%) & 5.4 & 25.8 \\
    \addlinespace
    Time per training step (min) & $\sim$400 & 40--60 \\
    Training success at step 30 (\%) & 9 & 19 \\
    \bottomrule
  \end{tabular*}
\end{table}

\paragraph{Before training.} The base model already performs much better with the code interface. It reaches 19.0\% on LIBERO and 25.8\% on RoboLab-120, against 1.6\% and 5.4\% reported for the pose interface~\citep{tang2026pear}.

\paragraph{During training.} We also train the base model with the pose interface on our 512 environments, with the same RL recipe. One training step takes about 400 minutes, against 40 to 60 minutes with the code interface. One reason is the lower success rate: more groups contain no successful episode and are discarded, so each step needs more rollouts. We stopped this run after 30 steps, when its success rate on the training environments was 9\%. With the code interface, the success rate at step 30 is 19\% (\cref{fig:trainval}), and the full 100 steps take less time than these 30 steps.

\paragraph{After training.} PRIME also transfers better than PEAR to RoboLab-120, which neither model is trained on (\cref{tab:main}).

Together, these results suggest why RL alone is efficient in our setting. The pose interface can also be trained with RL alone~\citep{tang2026pear}, but it starts from a much lower success rate, and each training step takes much longer. The code interface gives the base model a useful success rate before any training.

\subsection{Billiards as a Test of Physical Problem Solving}
\label{sec:prime-billiards}\label{sec:billiards}
Can a coding agent turn its knowledge of collision geometry into a precise physical action? We test PRIME on single-shot billiards in simulation, without task-specific training or tools. The robot must strike the white ball with a paddle to send the red ball into a designated pocket. The agent can test candidate trajectories in code and revise its plan over multiple turns, but it has only one chance to execute the shot. Even a graze during setup counts.

\paragraph{Task design.}
On 82\% of direct shots, aiming at the red ball's center would miss the pocket at the reference speed. Each layout has an \emph{aiming window}, the range of strike angles that lead to success at that speed. The window varies in width from $1.7^\circ$ to $7.2^\circ$ in the mixed set and from $1.0^\circ$ to $2.4^\circ$ in the narrow set (25 layouts each). The third setting requires a rebound off a cushion and includes both \emph{bank shots} and \emph{kick shots}.

\paragraph{Comparisons.}
To measure the effect of robot RL, we evaluate Qwen3.8-27B before and after training with the same Python interface, prompt, and inference budget. Both agents receive calibrated RGB views from the front and wrist cameras, without depth. For a system-level comparison, we evaluate three other agents built on the same backbone. PEAR~\citep{pear} predicts end-effector poses, RoMA~\citep{roma} uses motion primitives, and Fast-RUA~\citep{fastrua} executes Python with access to 3D perception tools. These systems differ in both their training procedures and their interfaces.

\begin{table}[!htbp]
\centering
\caption{\textbf{Billiards success rates (\%).} Rates use all 25 scheduled layouts per setting. Both Fast-RUA modes use the same checkpoint.}
\label{tab:prime-billiards}
\small
\begin{tabular*}{\linewidth}{@{\extracolsep{\fill}}lrrrr@{}}
\toprule
Agent & Direct (mixed) & Direct (narrow) & Cushion & Overall \\
\midrule
RoMA & 0 & 0 & 0 & 0 \\
Fast-RUA, thinking off & 0 & 0 & 0 & 0 \\
Fast-RUA, thinking on & 0 & 0 & 0 & 0 \\
PEAR & 0 & 8.0 & 8.0 & 5.3 \\
Qwen3.8-27B + our Python interface & 28.0 & 12.0 & 12.0 & 17.3 \\
\textbf{PRIME} & \textbf{40.0} & \textbf{36.0} & \textbf{32.0} & \textbf{36.0} \\
\bottomrule
\end{tabular*}
\end{table}

\paragraph{Results.}
With the Python interface held fixed, robot RL more than doubles the overall success rate from 17.3\% to 36.0\% (Table~\ref{tab:prime-billiards}). The gain is largest on narrow direct shots, where success triples from 12\% to 36\%. It rises from 28\% to 40\% on mixed direct shots and from 12\% to 32\% on cushion shots.

\paragraph{Where do shots go wrong?}
A missed shot can reflect errors in measuring the scene, choosing a direction, or executing the stroke. For direct shots, we annotate each trajectory up to the first motion of the white ball or the end of the trial if the ball never moves. Ground-truth positions, aiming windows and outcomes are hidden during annotation. To assess localization, we use the latest available estimates of both ball positions from each agent's plans or perception tools.

\smallskip
We recompute the aim offline using the same \emph{ghost-ball} rule for every agent. The rule targets the position the white ball's center should reach at impact to send the red ball toward the pocket. We supply the true pocket position and assume the white ball leaves its true starting point in the computed direction at the reference speed. The \emph{ideal execution success rate} is the fraction of these directions that fall within the aiming window. We then examine the agents' own solutions. We count a collision calculation whenever an agent explicitly computes a contact point, cut angle or equivalent collision solution in its reasoning or code, regardless of correctness. We count a viable shot plan when the agent's final plan explicitly specifies an intended direction within the aiming window. Finally, we check whether the paddle first moves the white ball during the intended stroke.

\begin{table}[tbp]
\centering
\caption{\textbf{Localization, calculation and execution on direct shots.} We use the larger of the two ball-center errors. Localization metrics use trials with recoverable ball positions. For calculation, planning, and first contact, we report the fraction of all available trials with explicit evidence of each behavior.}
\label{tab:prime-aim}
\small
\begin{tabular*}{\linewidth}{@{\extracolsep{\fill}}lrrrrr@{}}
\toprule
 & PEAR & Fast-RUA (off) & Fast-RUA (on) & Qwen3.8 & PRIME \\
\midrule
Median ball position error (mm) & 35 & 5 & 5 & 12 & 4 \\
Both balls localized within 10\,mm & 2\% & 96\% & 100\% & 46\% & 80\% \\
Ideal execution success rate & 12\% & 64\% & 58\% & 58\% & 70\% \\
\midrule
Computed collision geometry & 88\% & 0\% & 32\% & 100\% & 98\% \\
Planned a viable shot & 5\% & 0\% & 10\% & 32\% & 60\% \\
First contact during intended stroke & 14\% & 10\% & 12\% & 54\% & 72\% \\
Completed the task & 4\% & 0\% & 0\% & 20\% & 38\% \\
\bottomrule
\end{tabular*}
\end{table}

\paragraph{Locating the balls.}
PEAR explicitly computes collision geometry on 88.4\% of direct shots. Its median position error, however, exceeds one ball diameter (35.2 vs.\ 30\,mm). In the offline calculation, replacing only PEAR's ball estimates with the true positions raises the fraction of directions inside the window from 11.9\% to 90.5\%.

\paragraph{Choosing a shot.}
Fast-RUA's depth tool and PRIME's own RGB processing code yield similar median localization errors. We observe explicit collision calculations on 98\% of PRIME's direct shots, compared with 32\% for Fast-RUA with thinking enabled and 0\% with thinking disabled. On cushion shots, Fast-RUA with thinking enabled computes a contact point or cut angle in 64\% of cases but constructs a rebound route in only 4\%. PRIME constructs one in 100\% of cases.

\paragraph{Making contact.}
With thinking enabled, Fast-RUA moves the white ball during setup in 52\% of cases where its position estimates yield a viable direction. In 88\% of RoMA's trials, the white ball first moves as the paddle descends. Even with an accurate plan, the robot risks using up its only shot while positioning the paddle.

\subsection{How PRIME Solves Physical Problems}
\label{sec:prime-learned}\label{sec:behavior}

\paragraph{What the agent learns from robot RL.}
Qwen3.8 already computes collision geometry on every direct shot. After robot RL, the fraction of direct shots with a viable plan rises from 32\% to 60\% (Table~\ref{tab:prime-aim}). Most of the net gain in direct-shot success comes from layouts where only one agent plans a viable shot. These results suggest that robot RL helps the agent translate its existing knowledge of collision geometry into more accurate shot plans.

PRIME trains with RGB-D observations. Even with calibrated RGB images alone, it locates both balls within 10\,mm on 80\% of direct shots, up from 46\% for Qwen3.8. With the same ghost-ball rule and the true pocket position, replacing Qwen3.8's ball estimates with PRIME's raises the ideal execution success rate from 58\% to 70\% (Table~\ref{tab:prime-aim}). This suggests that improved spatial perception after robot RL contributes to more accurate shot planning.

Even when both agents accurately locate the balls, they differ in how they respond to a blocked direct shot. Neither agent is told to use a cushion. On cushion layouts where both agents locate the white and red balls within 10\,mm, PRIME computes a rebound route in 100\% of cases, compared with 71\% for Qwen3.8. On one layout, their estimates of all three ball positions agree within 1.5\,mm. Qwen3.8 recognizes that a direct shot is infeasible but never computes an alternative. PRIME identifies the yellow ball blocking the red ball's path to the pocket, tests alternative routes in Python, and banks the red ball off the near cushion to score.

Robot RL also improves the agent's ability to execute its planned stroke. On direct shots, the fraction of trials in which the intended stroke first moves the white ball rises from 54\% to 72\% (Table~\ref{tab:prime-aim}). In 24\% of Qwen3.8's trials, the white ball never moves. Robot RL reduces this failure rate to 6\%.

\paragraph{Changes in agent behavior.}
Table~\ref{tab:prime-interaction} compares Qwen3.8 and PRIME on LIBERO and RoboLab-120. Both use the same prompt and Python interface.

\begin{table}[!htbp]
\centering
\caption{\textbf{Behavior statistics on LIBERO and RoboLab-120.} We count a grasp as holding an object if the gripper width after closing exceeds 5\,mm. Rows marked with $*$ average over successful episodes. Arrows indicate the direction of change from Qwen3.8 to PRIME.}
\label{tab:prime-interaction}\label{tab:behavior}
\small
\setlength{\tabcolsep}{2.5pt}
\begin{tabular*}{\linewidth}{@{\extracolsep{\fill}}lccccc@{}}
\toprule
& \multicolumn{2}{c}{LIBERO} & \multicolumn{2}{c}{RoboLab-120} & \\
\cmidrule(lr){2-3}\cmidrule(lr){4-5}
 & Qwen3.8 & PRIME & Qwen3.8 & PRIME & \\
\midrule
Motion turns per episode$^{*}$ & 14.7 & 8.0 & 12.8 & 6.1 & $\downarrow$ \\
Other turns per episode$^{*}$ & 8.6 & 8.4 & 7.9 & 10.8 & -- \\
Motion commands per motion turn & 1.8 & 2.4 & 1.8 & 3.0 & $\uparrow$ \\
First grasp holds an object (\%) & 57.0 & 68.7 & 70.8 & 88.9 & $\uparrow$ \\
Grasps per episode$^{*}$ & 3.7 & 2.2 & 2.6 & 2.1 & $\downarrow$ \\
\midrule
Re-observes after a missed grasp (\%) & 67.3 & 95.2 & 78.8 & 99.4 & $\uparrow$ \\
\midrule
Episodes that define a function (\%) & 24.5 & 72.5 & 27.6 & 69.2 & $\uparrow$ \\
\bottomrule
\end{tabular*}
\end{table}

In successful LIBERO episodes, PRIME spends fewer turns moving the robot than Qwen3.8 (8.0 vs.\ 14.7) and nearly as many observing or computing (8.4 vs.\ 8.6). It issues more commands per motion turn (2.4 vs.\ 1.8). On RoboLab-120, PRIME also spends fewer turns moving (6.1 vs.\ 12.8) and more observing or computing (10.8 vs.\ 7.9). On tasks both models solve at least once, PRIME still averages fewer turns per successful episode on LIBERO (15.1 vs.\ 23.0) and RoboLab-120 (15.5 vs.\ 20.9).

PRIME is more likely to hold an object on the first grasp and makes fewer grasp attempts per successful episode on both benchmarks. When a grasp fails, PRIME explicitly requests a new observation in its code before trying again in 95.2\% of cases on LIBERO and 99.4\% on RoboLab-120, compared with 67.3\% and 78.8\% for Qwen3.8.

The fraction of episodes in which the agent defines a Python function rises from 24.5\% to 72.5\% on LIBERO and from 27.6\% to 69.2\% on RoboLab-120.

\begin{figure}[t]
\centering
\includegraphics[width=\linewidth]{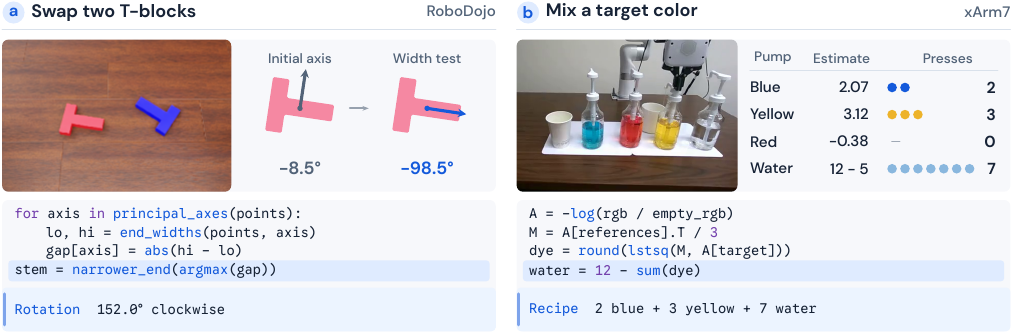}
\caption{\textbf{Task-specific computation.} PRIME (a) revises its estimate of the pink block's orientation and (b) computes a dye recipe. Code is condensed.}
\label{fig:prime-other}
\end{figure}

\paragraph{Writing task-specific programs.}
We next examine how PRIME uses code to translate observations into robot commands in two tasks (Figure~\ref{fig:prime-other}). In simulation, PRIME uses the relative orientations of two blocks to compute a gripper rotation. On a real robot, it uses a target color to determine how many times to press each pump.

To swap two T-blocks, PRIME identifies each stem by comparing the widths at opposite ends of both principal axes (Figure~\ref{fig:prime-other}a). The stem directions imply a $152.0^\circ$ clockwise rotation. The commanded gripper yaw changes by $151.97^\circ$ clockwise.

\smallskip
In Figure~\ref{fig:prime-other}b, PRIME estimates absorbance from RGB values and fits a mixture of dyes by least squares. It rounds the solution to two presses of blue and three of yellow, then completes the recipe with seven presses of the water pump.

\Needspace{7\baselineskip}
\begin{figure}[t]
  \centering
  \includegraphics[width=\textwidth]{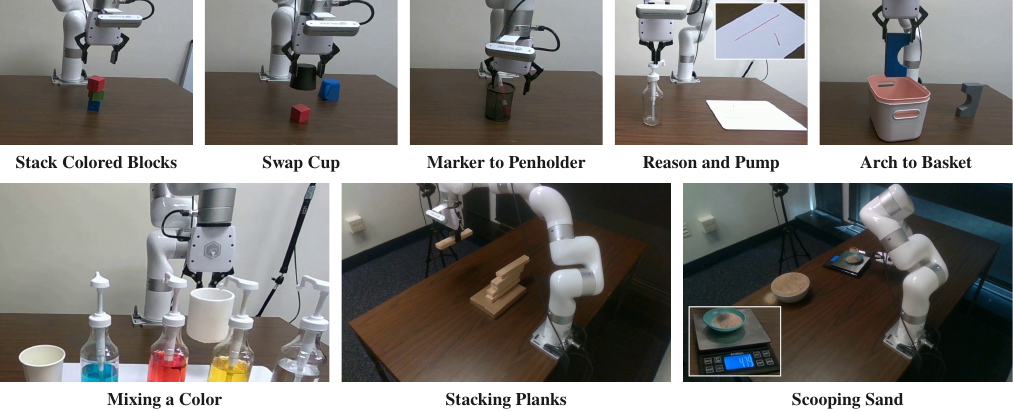}
  \caption{Real-robot tasks. Top: the five tasks of \cref{tab:real}. The inset in Reason and Pump shows the two line segments on the whiteboard, seen from a second camera. Bottom: three of the demonstrations. The inset in Scooping Sand shows the scale.}
  \label{fig:real}
\end{figure}

\subsection{Real-Robot Deployment}
\label{sec:real}
We deploy PRIME on a real xArm7 without any real-robot data. The model and the interface are the same as in simulation. The robot has one wrist camera and one third-person camera. As a reference, we run the base model with the same interface and prompt.

\begin{table}[!htbp]
  \caption{Real-robot results on an xArm7. Each entry is the number of successful trials out of five.}
  \label{tab:real}
  \centering
  \small
  \begin{tabular*}{\linewidth}{@{\extracolsep{\fill}}lcc@{}}
    \toprule
    Task & Base & PRIME \\
    \midrule
    Stack Colored Blocks & 2/5 & 5/5 \\
    Swap Cup & 2/5 & 4/5 \\
    Marker to Penholder & 0/5 & 4/5 \\
    Reason and Pump & 0/5 & 5/5 \\
    Arch to Basket & 3/5 & 5/5 \\
    \midrule
    Total & 7/25 & 23/25 \\
    \bottomrule
  \end{tabular*}
\end{table}

\paragraph{Tasks.} We evaluate five tasks (\cref{fig:real}). In Stack Colored Blocks, the robot stacks three blocks in a color order given in the instruction. In Swap Cup, a block is covered by an inverted cup, and the robot moves it under another cup. In Marker to Penholder, the robot picks up a marker and places it in a pen holder. In Reason and Pump, the robot derives a number from the scene, either the ratio of two line segments or the number of objects, and presses a pump that many times. In Arch to Basket, the robot puts an arch-shaped toy into a basket. Each task is run five times with different object placements, and both models are evaluated on the same placements. Success is judged by a human.

\paragraph{Results.} \cref{tab:real} shows the results. PRIME succeeds in 23 of 25 trials, and the base model in 7 of 25. The gap is largest on Marker to Penholder and Reason and Pump, where the base model fails in all trials. Reason and Pump requires the model to compute a number from the scene before it acts, and PRIME succeeds in all five trials.

\paragraph{Demonstrations.} We also show four longer tasks in which the robot must measure and compute before it acts. They use detailed instructions and are not part of the 25 trials in \cref{tab:real}. \cref{fig:real} (bottom) shows three of them. \emph{Plotting a formula} (\cref{fig:teaser}): PRIME reads a formula from a card, locates the axes drawn by hand on a whiteboard, and draws the curve with one call of \texttt{move\_tcp\_path}. \emph{Mixing a color}: PRIME measures the color of a target cup in the image, solves for the number of pumps of water and of three dyes, and then carries a mug from spout to spout and presses the pumps. \emph{Stacking planks}: PRIME stacks six planks on a box so that the top plank reaches as far past the edge as possible, and it re-measures and re-plans after each placement. \emph{Scooping sand}: PRIME scoops 50\,g of sand onto a scale, and it reads the scale after each scoop to decide the next one.

\subsection{General Capabilities and New Tools}
\label{sec:general}
\label{sec:tools}
\paragraph{General capabilities.} RL in robot environments could damage the general abilities of the model. We therefore compare PRIME with the base model on nine benchmarks that do not involve robots~\citep{rein2023gpqa,jain2024livecodebench,pyatkin2025ifbench,yue2024mmmu,yue2024mmmupro,xai2024realworldqa,geminirobotics2025}. They cover reasoning, coding, instruction following, and visual understanding. \cref{tab:general} shows the results. The differences are small: every difference is within 2.3 points, and its 95\% confidence interval contains zero. Robot training does not measurably change the general capabilities of the model.

\begin{table}[!htbp]
  \caption{Scores (\%) on nine benchmarks that do not involve robots, before and after robot training.}
  \label{tab:general}
  \centering
  \small
  \begin{tabular*}{\linewidth}{@{\extracolsep{\fill}}lccc@{}}
    \toprule
    Benchmark & Base & PRIME & $\Delta$ \\
    \midrule
    AIME 2026 & 98.3 & 98.3 & $\phantom{+}0.0$ \\
    GPQA Diamond & 87.9 & 88.9 & $+1.0$ \\
    LiveCodeBench & 89.7 & 90.0 & $+0.3$ \\
    IFBench & 83.3 & 81.0 & $-2.3$ \\
    \addlinespace
    MMMU (val) & 82.0 & 81.9 & $-0.1$ \\
    MMMU-Pro (standard) & 76.5 & 75.5 & $-1.0$ \\
    MMMU-Pro (vision) & 75.1 & 74.9 & $-0.2$ \\
    RealWorldQA & 83.4 & 82.5 & $-0.9$ \\
    ERQA & 64.5 & 66.0 & $+1.5$ \\
    \bottomrule
  \end{tabular*}
\end{table}

\paragraph{New tools.} PRIME is trained without perception tools. We test whether it can use tools that it has never seen. At test time, we add three functions to the robot API: a segmentation function based on SAM~3~\citep{carion2026sam3}, a grasp sampler based on GraspGen~\citep{murali2025graspgen}, and a motion planner with collision avoidance based on cuRobo~\citep{sundaralingam2023curobo}. We describe them in the system prompt. The model is not trained further. With the new tools (last row of \cref{tab:main}), the success rate of PRIME rises from 56.5\% to 61.5\% on LIBERO, from 46.4\% to 51.7\% on RoboLab-120, and from 11.7\% to 17.4\% on RoboDojo. This suggests that training without tools does not prevent the model from using tools later.

\section{Discussion and Conclusion}
\label{sec:conclusion}
We presented PRIME, a framework for training general-purpose coding agents to control robots through multi-turn RL. Compared with predicting end-effector poses, writing code gives the base model a higher initial success rate and shortens each RL update. Scaling from 32 to 512 procedural environments improves zero-shot transfer at a fixed number of RL updates. Trained entirely in simulation, PRIME transfers to four held-out benchmarks and a real robot while retaining the general capabilities of the base model.

Our analysis suggests that robot RL can build on computational abilities already present in general-purpose coding agents. Through physical interaction, agents learn to ground their computations in sensor observations, translate the results into feasible actions, and seek feedback when execution goes wrong. Programmable physical worlds provide a way to train these capabilities at scale while leaving the choice of solution to the agent.

\paragraph{Limitations.} First, PRIME is slow. The model reasons at length in every turn, and our training objective does not penalize the length of the reasoning or the number of turns. Second, our real-robot evaluation is limited to five tasks, and more complex real-world tasks currently require detailed instructions. Third, the reasoning of the model degrades when an episode becomes long. We leave faster inference, for example through an objective that accounts for the cost of reasoning, and training on more environments to future work.

\printbibliography
\end{document}